\documentclass[11pt]{article}

\usepackage[preprint]{acl}
\usepackage{times}
\usepackage{latexsym}
\usepackage[T1]{fontenc}
\usepackage[utf8]{inputenc}
\usepackage{microtype}
\usepackage{inconsolata}
\usepackage{amsmath}
\usepackage{amssymb}
\usepackage{amsthm}
\usepackage{booktabs}
\usepackage{graphicx}
\usepackage{xcolor}
\usepackage{enumitem}
\usepackage{xspace}
\usepackage{tikz}
\usetikzlibrary{arrows.meta,calc,positioning}
\usepackage{algorithm}
\usepackage{algpseudocode}

\newtheorem{proposition}{Proposition}

\newcommand{\method}{\textup{\textsc{Stencil}}\xspace}
\newcommand{\hv}[1]{{?}#1}
\newcommand{\chk}{\mathsf{Chk}}
\newcommand{\lib}{\mathcal{L}}

\title{Make Each Mistake Only Once: Certified Lifting of Reasoning Nogoods across Problems}

\author{
Chenxi Hu$^{1}$,
Zhihao Yang$^{1}$,
Ruoxi Jiang$^{2}$,
Qisong Li$^{2}$,
Bowen Han$^{1}$,
Junjie Peng$^{1}$,\\
$^{1}$School of Information Science and Engineering, East China University of Science and Technology\\
$^{2}$School of Computer Science and Artificial Intelligence, Wuhan University of Technology
}

\begin{document}
\maketitle

\begin{abstract}
Conflict-driven search for language-model reasoning learns \emph{nogoods},
combinations of claims that a verifier has shown cannot hold together.  These
nogoods are tied to the constants of one problem, so a misconception such as
averaging two speeds over equal distances is rediscovered in every problem
that invites it, and matching them by learned entailment risks pruning valid
reasoning.  We present \method, which lifts each conflict into a
\emph{stencil}, claim patterns with variables and a side condition, keeping
only abstractions that a symbolic checker certifies.  Stencils match new
problems by first-order matching and execution of the side condition, with no
model calls, and a library shared across a stream of problems is consolidated
by least general generalization.  We prove that certified stencils never prune
a valid solution of any problem in the family and that a library discovers each
failure mode once.  On rate problems, the 24 Game, and Blocksworld with
Qwen2.5-7B, \method reaches 78.4\% macro accuracy, 4.6 points above per-problem
nogoods, with 21\% fewer generated tokens and 25\% fewer checker calls, and it
prunes no valid path, whereas learned-entailment transfer prunes unsafely 2.3\%
of the time.
\end{abstract}

\section{Introduction}
\label{sec:intro}

\begin{figure*}[t]
\centering
\resizebox{\textwidth}{!}{
\definecolor{tInk}{HTML}{2E2A35}
\definecolor{tPlum}{HTML}{5E3C99}
\definecolor{tCut}{HTML}{E66101}
\definecolor{tOk}{HTML}{6B7F2A}
\def\fsm{\fontsize{7}{8.4}\selectfont}
\providecommand{\hv}[1]{{?}#1}
\begin{tikzpicture}[
  >=Latex,
  head/.style={anchor=west, text=tInk, font=\small\bfseries},
  note/.style={text=tInk!80, font=\fsm, align=left, anchor=north west},
  claim/.style={draw=tInk!35, fill=white, rounded corners=1.5pt, line width=0.4pt,
    font=\fsm, text=tInk, anchor=north west, inner xsep=3pt, inner ysep=2pt,
    text width=4.3cm, align=left},
  hot/.style={claim, draw=tPlum, line width=0.9pt, fill=tPlum!7},
  bad/.style={claim, draw=tCut, line width=0.7pt, dashed},
  card/.style={draw=tPlum, line width=0.9pt, fill=tPlum!6, rounded corners=4pt,
    inner sep=5pt, font=\fsm, text=tInk, align=left, anchor=north west},
  prob/.style={draw=tInk!35, rounded corners=3pt, fill=white, inner sep=4pt,
    font=\fsm, text=tInk, align=left, text width=5.2cm, anchor=north west},
]
\node[head] at (-0.1,3.1) {(a) Problem 12: one conflict};
\node[note] at (-0.05,2.75) {Equal halves of a 120\,km trip at 60 and 40\,km/h.};
\node[hot]   (c1) at (0,2.3) {$c_1$: $d_1=d_2=60$ km};
\node[claim] (c2) at (0,1.78) {$c_2$: $v_1=60$, $v_2=40$ km/h (given)};
\node[hot]   (c3) at (0,1.26) {$c_3$: $\bar v=(60+40)/2=50$ km/h};
\node[bad]   (c4) at (0,0.74) {$c_4$: $t=120/50=2.4$ h \hfill\textcolor{tCut}{$\times$}};
\node[note] at (-0.05,0.2)
  {The time check $60/60+60/40=2.5$ h fails.\\Minimized conflict: $\{c_1,c_3\}$ if $v_1\neq v_2$.};

\node[head] at (5.45,3.1) {(b) Certified lifting};
\node[note] at (5.5,2.75) {Replace constants by variables; keep each\\abstraction the symbolic checker certifies.};
\node[card] (st) at (6.2,1.98)
  {\textbf{stencil} $s$\\[2pt]
   $\hv{d_1}=\hv{d_2}$\\
   $\hv{\bar v}=(\hv{v_1}+\hv{v_2})/2$\\[2pt]
   \textcolor{tPlum}{if} $\hv{v_1}\neq\hv{v_2}$};
\node[note, text width=4.7cm] at (5.5,0.42)
  {\textcolor{tOk!80!black}{\textbf{certified}}: for all values with
   $\hv{v_1}\neq\hv{v_2}$, the time from $\hv{\bar v}$ differs from
   $\hv{d_1}/\hv{v_1}+\hv{d_2}/\hv{v_2}$};
\node[note, text width=4.7cm] at (5.5,-0.45)
  {\textcolor{tCut}{\textbf{rejected}}: dropping $\hv{d_1}=\hv{d_2}$, because
   suitably unequal legs make the mean correct.};
\draw[->, tPlum, line width=0.7pt] (4.65,1.4) -- (6.1,1.4);

\node[head] at (10.95,3.1) {(c) The stencil across a stream};
\node[prob] (p31) at (11.0,2.75)
  {\textbf{Problem 31}: a round trip at 30 and 50 km/h\\
   proposal $\bar v=(30+50)/2$\\
   \textcolor{tCut}{matched and $30\neq50$: pruned unverified}};
\node[prob] (p44) at (11.0,1.62)
  {\textbf{Problem 44}: both legs at 90 km/h\\
   proposal $\bar v=(90+90)/2$\\
   \textcolor{tOk!80!black}{matched but $90=90$: kept, and correct}};
\node[prob] (p58) at (11.0,0.49)
  {\textbf{Problem 58}: ``the mean of 8 and 12 km/h''\\
   normalizes to $\bar v=(8+12)/2$\\
   \textcolor{tCut}{matched and $8\neq12$: pruned unverified}};
\draw[->, tPlum, line width=0.7pt] (8.95,1.75) -- (10.9,2.3);
\draw[->, tPlum, line width=0.7pt] (8.95,1.55) -- (10.9,1.2);
\draw[->, tPlum, line width=0.7pt] (8.95,1.35) -- (10.9,0.1);
\node[note] at (11.0,-0.6)
  {One discovery and two prunes; nogoods kept per\\problem would rediscover the conflict in each.};
\end{tikzpicture}}
\caption{\method on the toy stream of Appendix~\ref{app:example}.
\textbf{(a)}~In problem~12, the model averages two speeds over equal halves of
a trip.  A later time check fails, and the conflict is minimized to the claims
$c_1$ (equal distances) and $c_3$ (the arithmetic mean), under the predicate
$v_1\neq v_2$.  \textbf{(b)}~\method abstracts the constants of the conflict and
keeps each abstraction that a symbolic checker certifies: the resulting
stencil fails for every equal-distance trip with unequal speeds.  Dropping the
equal-distance pattern is rejected, because legs of equal duration make the
arithmetic mean correct.  \textbf{(c)}~In later problems, the stencil matches
proposals by first-order matching of normalized claims.  It prunes problems~31
and~58 before any verifier call, and its side condition keeps the correct
mean of problem~44.}
\label{fig:overview}
\end{figure*}
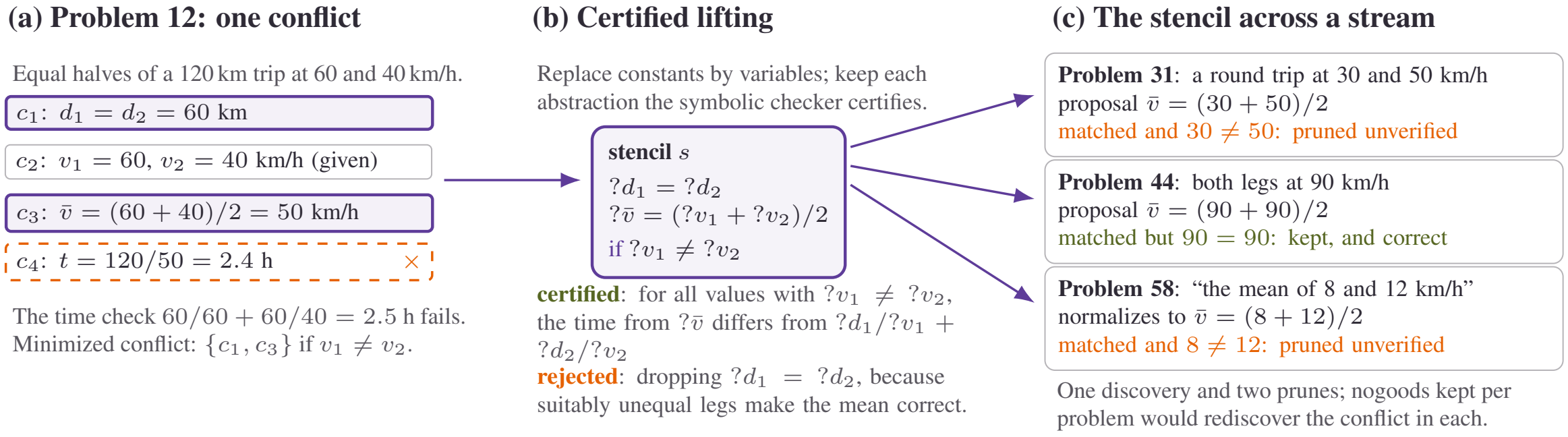

Test-time search lets a language model propose reasoning steps and a verifier
check them \citep{yao2023tree,besta2024graph,kambhampati2024llmmodulo}.
Conflict-driven variants go further: when a check fails, they ask which
earlier claims caused the failure, record that combination as a
\emph{nogood}, and prune any later proposal that would recreate it, as
conflict-driven clause learning does in SAT solvers
\citep{silva1999grasp,moskewicz2001chaff}.  A nogood saves the cost of
discovering the same failure twice within one search.

The same failures, however, recur across problems far more than within one.
A model that averages two speeds over equal distances will do so in every
round-trip problem it meets; one that forgets to convert minutes to hours
will forget again.  A nogood learned in one problem names that problem's
numbers and entities, so it cannot fire on the next problem, and each
occurrence is rediscovered with a failed check, a conflict analysis, and a
regenerated suffix.  Matching nogoods by learned entailment widens their reach
within a problem, but a matcher that judges ``$\bar v=(30+50)/2$'' to entail
``$\bar v=(60+40)/2$'' is wrong, and a matcher loose enough to transfer
misconceptions across problems is loose enough to prune valid reasoning.

\method takes the opposite route to generality.  It keeps nogoods exact, but
lifts each one to the most general form in which its failure can still be
\emph{proved}.  A conflict comes with the reason it fails, such as an
inconsistency with the definition of average speed.  \method replaces the
constants of the conflict by variables, one at a time, and asks a symbolic
checker whether the failure still holds for every value; it keeps the
abstractions that pass and records the condition under which the failure holds
(Figure~\ref{fig:overview}).  The result, a \emph{stencil}, is matched by
first-order matching of normalized claims and execution of its condition, so
it applies to any problem of the task family without a learned matcher, and a
library of stencils accumulates over a stream of problems.

On streams of rate problems, 24 Game instances, and Blocksworld plans,
\method reaches 78.4\% macro accuracy with Qwen2.5-7B-Instruct, 4.6 points above
per-problem nogoods, with 21\% fewer generated tokens and 25\% fewer checker
calls.  It blocks 72.8\% of recurrences of known failure modes without a single
unsafe prune, whereas a learned entailment matcher blocks more but prunes
unsafely 2.3\% of the time.  Its 1,517 certified conflicts consolidate into 316
stencils, and from the first to the last 100 problems of a stream, checker calls
fall by 25--47\%.

Our contributions are:
\begin{itemize}[leftmargin=*,nosep]
  \item \textbf{Certified lifting.}  Conflicts are generalized into stencils
  by abstraction steps that a symbolic checker certifies, which makes every
  stencil sound for every problem of the task family in which its side
  condition holds.
  \item \textbf{Exact matching.}  Stencils match by first-order matching and
  side-condition execution over normalized claims, replacing learned
  entailment: matching costs no model calls and adds no false positives
  beyond unsound certificates.
  \item \textbf{A consolidated library.}  Across a stream of problems,
  subsumed stencils are removed and pairs are merged by least general
  generalization when the merge is re-certified, so the library grows with
  the number of failure modes rather than the number of problems.
  \item \textbf{Steering without certificates.}  Conflicts that cannot be
  certified, such as those from learned verifiers, become soft stencils that
  are shown to the proposer as patterns to avoid but never prune.
\end{itemize}

\section{Preliminaries}
\label{sec:prelim}

\paragraph{Claims.}
Problems $x$ come from a task family with domain axioms $T$, such as arithmetic,
the definitions of rates and averages, or the rules of a planning domain.  A
reasoning step emits a \emph{claim}, a normalized first-order term built from
the family's symbols, such as $\mathsf{avgspeed}(\bar v)$ or
$\bar v=(60+40)/2$, and from \emph{constants} that the problem introduces:
numbers, quantities, and entity names.  Normalization is deterministic: it
canonicalizes numbers, units, and commutative operators and maps phrasings
such as ``the mean of the two speeds'' to the same term.  The givens of the
problem are claims as well, so a state $s$ is the set of claims made so far.

\paragraph{Conflicts and certificates.}
When a check fails, a conflict extractor returns a set of claims $C\subseteq s$
and a predicate $\phi$ over their constants, minimized so that removing a claim
would lose the failure.  The conflict is \emph{certified} if a symbolic checker
$\chk$, such as a computer algebra system, an arithmetic evaluator, or a
planner's action model, proves $T\cup C\cup\{\phi\}\vdash\bot$.  A certified
conflict is sound for its problem: no valid solution, which is consistent with
$T$, contains $C$ while $\phi$ holds.  Per-problem nogoods store certified
conflicts with their constants and prune any proposal that completes one.

\paragraph{Streams.}
\method solves problems $x_1,x_2,\dots$ of one family in sequence and keeps a
library $\lib$ of stencils across them.  It never uses reference answers, so
the library is built from verifier failures alone.

\section{\method}
\label{sec:method}

\subsection{Stencils}
\label{sec:stencil}

A \emph{stencil} $\sigma=(P,\psi)$ is a set of claim patterns $P$, terms whose
leaves may be variables $\hv{u}$, and a side condition $\psi$ over those
variables.  A substitution $\theta$ maps variables to constants, and $\sigma$
\emph{matches} a state $s$ under $\theta$ if $P\theta\subseteq s$ and $\psi\theta$
evaluates to true.  The stencil is \emph{certified} if $\chk$ proves
\begin{equation}
  T\vdash\forall\bar u\,\Bigl(\psi(\bar u)\rightarrow\neg\textstyle\bigwedge P(\bar u)\Bigr),
  \label{eq:certified}
\end{equation}
that is, the patterns are jointly inconsistent with the axioms for every value
that satisfies the side condition.  A per-problem nogood is a stencil with no
variables.

\subsection{Certified Lifting}
\label{sec:lift}

Given a certified conflict $(C,\phi)$, \method generalizes it one constant
occurrence at a time.  It starts from the ground stencil $(C,\phi)$, replaces
the next occurrence of a constant by a fresh variable, and asks $\chk$ to
certify Equation~\ref{eq:certified} for the result.  The checker returns
\emph{certified}, \emph{certified under} a condition $\psi'$, the set of values
for which the inconsistency holds, or \emph{not certified}.  In the first two
cases the abstraction is kept and $\psi$ is conjoined with $\psi'$; otherwise
the constant is restored.  When two occurrences abstract to variables whose
equality the certificate needs, as $\hv{d_1}=\hv{d_2}$ in
Figure~\ref{fig:overview}, the equality stays as a pattern.  The procedure
visits each occurrence once, in a fixed order that abstracts problem-specific
constants, such as given quantities, before structural ones, such as the 2 in
an arithmetic mean.  If no abstraction is certified, the stencil remains the
ground nogood.

The checker determines how far a conflict lifts.  An algebraic inconsistency,
like the averaging error, lifts to all values under a side condition.  A
dead end in an arithmetic game, where the remaining numbers cannot reach the
target, lifts only to a multiset of numbers, which transfers exactly to every
problem that reaches it.  A plan failure lifts over renamings of blocks
because the action model treats blocks symmetrically.  Appendix~\ref{app:procedures}
lists the checkers and abstraction orders we use.

\subsection{Exact Matching}
\label{sec:match}

Each new claim is matched against the library before the verifier runs.  The
library is indexed by the head symbols of its patterns, so a claim retrieves
only stencils with a pattern of the same shape.  For each retrieved stencil,
\method extends the substitution that matches the new claim by matching the
remaining patterns against the state, evaluates the side condition, and
prunes the proposal if some substitution succeeds.  Matching is first-order
matching of ground claims against patterns, decided by syntax after
normalization; no language model is called, and two claims match only if
their normalized forms are instances of the same patterns.  In
Figure~\ref{fig:overview}, problem~58's ``mean of 8 and 12'' normalizes to the
same term as problem~31's proposal, while problem~44's mean of equal speeds
fails the side condition and is kept.

\begin{algorithm}[t]
\caption{\method on a stream}
\label{alg:stencil}
\small
\begin{algorithmic}[1]
\State $\lib\gets\emptyset$
\For{each problem $x$}
  \State $s\gets$ givens of $x$
  \While{$x$ unsolved and budget remains}
    \State propose claim $c$, prompted with soft stencils near $s$
    \If{a certified $\sigma\in\lib$ matches $s\cup\{c\}$}
      \State prune $c$ \Comment{no verifier call}
    \ElsIf{the check of $s\cup\{c\}$ fails}
      \State $(C,\phi)\gets$ minimized conflict
      \If{$(C,\phi)$ is certified}
        \State $\sigma\gets\Call{Lift}{C,\phi}$; \Call{Insert}{$\lib,\sigma$}
      \Else
        \State add $(C,\phi)$ to $\lib$ as soft
      \EndIf
      \State backjump in $s$
    \Else
      \State $s\gets s\cup\{c\}$
    \EndIf
  \EndWhile
\EndFor
\end{algorithmic}
\end{algorithm}

\subsection{A Library over a Stream}
\label{sec:library}

A stencil $\sigma_1=(P_1,\psi_1)$ \emph{subsumes} $\sigma_2=(P_2,\psi_2)$ if
some substitution $\theta$ gives $P_1\theta\subseteq P_2$ and $\psi_2$ implies
$\psi_1\theta$; every state that $\sigma_2$ matches is then matched by $\sigma_1$.
\textsc{Insert} discards a new stencil that is subsumed and removes the stencils
it subsumes.  It then tries to merge the new stencil with the library stencil
whose patterns share the most head symbols: the merge takes the least general
generalization of the two pattern sets \citep{plotkin1970note}, the most
specific patterns of which both are instances, with the disjunction of the two
side conditions mapped onto the shared variables, and keeps it only if $\chk$
certifies it.  A certified merge subsumes both stencils, which are removed.  The
library therefore stays an antichain under subsumption, and repeated
discoveries of one failure mode in different guises collapse into one stencil.

\subsection{Steering without Certificates}
\label{sec:soft}

Some conflicts cannot be certified, for instance those from a learned
verifier or a test failure whose cause the test does not localize.  \method
lifts their constants syntactically, in the same order, and stores them as
\emph{soft} stencils that never prune.  Before each proposal, the prompt lists
the stencils, soft and certified, that the current state matches except for a
single pattern, phrased as combinations to avoid.  Steering changes what the
model proposes but not what the search may accept, so soft stencils cannot
remove a valid solution; a soft stencil whose avoided pattern later appears in
an accepted solution is dropped.

\begin{table*}[t]
\centering
\small
\setlength{\tabcolsep}{6pt}
\begin{tabular}{@{}lcccccc@{}}
\toprule
Method & Rate & 24 Game & Blocksworld & Macro & Tokens & Checks \\
\midrule
No nogoods & 78.2 & 71.4 & 59.0 & 69.5 & 10.6K & 40.0 \\
Per-problem nogoods & 82.5 & 75.8 & 63.1 & 73.8 & 9.1K & 33.8 \\
Shared ground nogoods & 82.8 & 76.0 & 63.3 & 74.0 & 9.0K & 33.1 \\
Learned-entailment transfer & 86.0 & 77.8 & 67.1 & 77.0 & 7.5K & 27.0 \\
\method & \textbf{87.6} & \textbf{79.1} & \textbf{68.4} & \textbf{78.4} & \textbf{7.2K} & \textbf{25.3} \\
\midrule
Oracle failure-mode library & 89.2 & 81.0 & 70.1 & 80.1 & 6.4K & 20.7 \\
\bottomrule
\end{tabular}
\caption{Accuracy (\%) on the three task streams with Qwen2.5-7B-Instruct,
averaged over three stream orders, with generated tokens and search-time
checker calls per problem.  Lifting queries to the symbolic checker are
reported separately in Table~\ref{tab:cost}.  Bold marks the best
non-oracle method.}
\label{tab:main}
\end{table*}

\section{Analysis}
\label{sec:analysis}

\paragraph{Soundness across problems.}
Certification is what makes a stencil safe on problems it has never seen.

\begin{proposition}[Certified stencils are sound]
\label{prop:sound}
If $\sigma=(P,\psi)$ is certified, then for every problem of the family and every
state $s$ that $\sigma$ matches under some $\theta$, no valid solution contains
$s$.  Hence pruning by certified stencils never removes a valid solution of any
problem in the family.
\end{proposition}

\noindent\textit{Proof.}
Instantiating the universally quantified statement of
Equation~\ref{eq:certified} with $\theta$ gives
$T\vdash\psi\theta\rightarrow\neg\bigwedge P\theta$.  Since $\sigma$ matches $s$,
$\psi\theta$ holds and $P\theta\subseteq s$, so $T\cup s\vdash\bot$.  A valid solution is
consistent with $T$ and therefore cannot contain $s$.  The axioms $T$ belong to
the family and contain no problem constants, which is what allows the same
certificate to apply to every problem.\hfill$\square$

\noindent
Lifting preserves this property step by step: every kept abstraction is
certified by construction, and the ground starting point is the certified
conflict itself.

\paragraph{Matching adds no errors.}
The second result separates the risk of pruning from the matcher.

\begin{proposition}[Exact matching]
\label{prop:match}
If \method prunes a proposal by a certified stencil, the proposal completes a
state that the stencil matches syntactically and whose side condition holds.
Unsafe pruning can therefore arise only from an unsound certificate, never from
matching.  Matching a claim costs no model calls, and its time is linear in the
number of retrieved stencils times the cost of extending a substitution over the
state.
\end{proposition}

\noindent\textit{Proof.}
Pruning requires a substitution $\theta$ with $P\theta\subseteq s\cup\{c\}$ and
$\psi\theta$ true, both checked syntactically or by evaluation, so it occurs exactly
when the stencil matches, and Proposition~\ref{prop:sound} applies.  The index
returns only stencils with a pattern of the new claim's head symbol, and each
is decided by first-order matching, which needs no model.\hfill$\square$

\noindent
Learned entailment matching couples the two risks: a threshold loose enough to
reuse a nogood on paraphrases also accepts some claims that do not entail it.
\method gives up paraphrases that normalization does not identify, and in
exchange the only source of unsafe pruning is the checker.

\paragraph{Consolidation.}
Merging keeps the library small without losing what it prunes.

\begin{proposition}[Consolidation]
\label{prop:merge}
Every library operation keeps the set of states that the library matches at
least as large, and every certified merge replaces two stencils by one.  The
library is an antichain under subsumption after every insertion.
\end{proposition}

\noindent\textit{Proof sketch.}
Discarding a subsumed stencil or removing stencils that the new one subsumes
loses no matched state by the definition of subsumption.  The least general
generalization of two pattern sets has both as instances
\citep{plotkin1970note}, and the merged side condition is implied by each original
condition under the corresponding substitution, so the merge subsumes both
stencils, which can then be removed.  Certification of the merge keeps it sound
by Proposition~\ref{prop:sound}.  Appendix~\ref{app:proofs} gives the details.\hfill$\square$

\paragraph{Discovering each mistake once.}
The benefit of a shared library is that a failure mode is paid for once.

\begin{proposition}[Discovery cost]
\label{prop:discovery}
Let a stream of $n$ problems be drawn independently, and let failure mode $m$,
among $M$ modes, occur in a problem with probability $p_m$ and be covered by a
certified stencil once discovered.  With a library, the expected number of
discoveries is $\sum_m\bigl(1-(1-p_m)^n\bigr)\le\min\bigl(M,\,n\sum_m p_m\bigr)$.
With per-problem nogoods, each problem in which a mode occurs discovers it at
least once, for at least $n\sum_m p_m$ discoveries in expectation.
\end{proposition}

\noindent\textit{Proof.}
With the library, mode $m$ is discovered in the first problem in which it
occurs and pruned thereafter, so it is discovered once if it occurs in any of the
$n$ problems, which has probability $1-(1-p_m)^n\le\min(1,np_m)$.  Per-problem
nogoods start empty in each problem, so every occurrence must be discovered
anew, and the expectation is $np_m$ per mode.\hfill$\square$

\noindent
The saving grows with the stream: the library's discoveries are bounded by
the number of modes, while per-problem learning pays in proportion to the
number of problems.  The assumption that one stencil covers a mode is where
lifting enters; a mode whose occurrences lift to different stencils is
discovered once per stencil, and consolidation reduces that number.

\section{Experiments}
\label{sec:experiments}

\subsection{Setup}
\label{sec:setup}

\begin{figure}[t]
\centering
\includegraphics[width=\columnwidth]{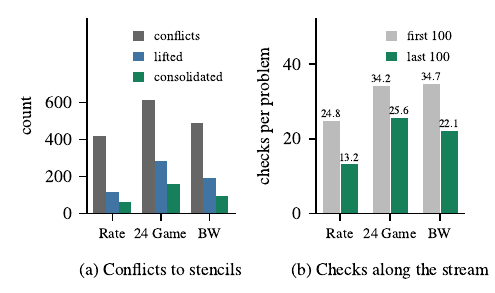}
\caption{(a)~Certified conflicts, distinct stencils after lifting, and
stencils after consolidation for each stream.  (b)~Checker calls per problem
in the first and last 100 problems of each stream.  BW is Blocksworld; the
numbers are in Appendix~\ref{app:numbers}.}
\label{fig:stream}
\end{figure}

\begin{table}[t]
\centering
\small
\setlength{\tabcolsep}{3pt}
\begin{tabular}{@{}lccccc@{}}
\toprule
& \multicolumn{2}{c}{Accuracy} & \multicolumn{2}{c}{Checks} & \\
\cmidrule(lr){2-3}\cmidrule(lr){4-5}
Stream & First & Last & First & Last & Library \\
\midrule
Rate & 82.1 & 90.3 & 24.8 & 13.2 & 63 \\
24 Game & 76.3 & 81.7 & 34.2 & 25.6 & 159 \\
Blocksworld & 64.0 & 72.2 & 34.7 & 22.1 & 94 \\
\bottomrule
\end{tabular}
\caption{The first and last 100 problems of each stream under \method:
accuracy (\%), checker calls per problem, and the final number of stencils.}
\label{tab:stream}
\end{table}

\paragraph{Models and budgets.}
Qwen2.5-7B-Instruct \citep{yang2024qwen25} proposes claims at temperature 0.7 and
top-$p$ 0.95, and Qwen2.5-14B-Instruct serves as the critic on the tasks without
certified checkers.  Each problem has a budget of 16K generated tokens and 64
search-time checker calls.  Every family keeps its own library, and results are
averaged over three random orders of each stream.  Normalization rules and
hyperparameters are set on 200 development problems that do not enter the
test streams.  Accuracy, tokens, checker calls, and transfer along the stream
are measured with live generation and online steering, using the same problem
orders and random seeds for every method, so proposals may diverge between
methods.  Safety, prune precision, and reachability are measured separately on
frozen candidate lattices generated in advance, on which all matchers see the
same proposals.

\paragraph{Streams.}
\emph{Rate} is RateStream-600, a synthetic stream we construct from 12
handwritten templates, each instantiated 50 times with exact rational
parameters and canonical units; its topics are average speed over equal
distances or equal times, combined work, weighted averages, flow rates, and
unit conversion.  Formal constraints and answers are generated symbolically,
200 further instances form its development set, and a computer algebra system
serves as the checker.  \emph{24 Game} has 1,000
solvable instances from the Tree of Thoughts collection \citep{yao2023tree},
checked by an exhaustive rational-arithmetic solver.  \emph{Blocksworld} has 500
PlanBench instances \citep{valmeekam2023planbench}, checked by the action
model.  On MATH-500 \citep{lightman2024verify} and HumanEval
\citep{chen2021codex}, which lack certified checkers, only soft stencils are
used.

\paragraph{Methods.}
All methods share the proposer, the checkers, the conflict minimization, and
the backjumping, and differ in what they learn from conflicts.  \emph{No
nogoods} learns nothing.  \emph{Per-problem nogoods} keep ground conflicts
within each problem.  \emph{Shared ground nogoods} keep them across the stream
without lifting, so they fire only on identical claims.  \emph{Learned-entailment
transfer} keeps ground nogoods across problems and matches them to
semantically similar claims with a learned entailment model, without lifting or
certifying the transferred matches.  The \emph{oracle failure-mode library}
starts from every failure mode in the benchmark's annotated catalog, each
with a certified stencil of maximal generality; it is an upper bound that
cannot be deployed.  Without certified checkers, \emph{verifier-guided search}
is checker-guided chronological repair without memory across problems, and the
\emph{experience memory} keeps natural-language lessons across problems in the
style of Dynamic Cheatsheet \citep{suzgun2025cheatsheet}.

\paragraph{Safety metrics.}
On the frozen lattices, a pruned proposal is \emph{unsafe} if its subtree
contains a terminal state that the checker accepts, and \emph{safe} otherwise.
\emph{Prune precision} is the share of pruned proposals that are safe, and the
\emph{reachability loss} is the drop, in points, in the share of problems whose
lattice still reaches an accepted terminal after pruning.  \emph{Transfer
recall} is the number of blocked recurrences divided by the number of
opportunities for a recurrence of an already discovered failure mode.

\begin{table}[t]
\centering
\small
\setlength{\tabcolsep}{3pt}
\begin{tabular}{@{}lcccc@{}}
\toprule
Matcher & Recall & Precision & Unsafe & Loss \\
\midrule
Ground exact & 18.4 & \textbf{100.0} & \textbf{0} & \textbf{0} \\
Learned entailment & \textbf{88.7} & 97.7 & 2.3\% & 1.8 \\
\method exact & 72.8 & \textbf{100.0} & \textbf{0} & \textbf{0} \\
\midrule
Oracle & 100.0 & 100.0 & 0 & 0 \\
\bottomrule
\end{tabular}
\caption{Matchers: transfer recall and prune precision (\%), share of unsafe
prunes, and reachability loss in points.}
\label{tab:safety}
\end{table}

\subsection{Main Results}
\label{sec:main}

\method is the most accurate non-oracle method on all three streams
(Table~\ref{tab:main}).  Its macro accuracy is 78.4\%, 4.6 points above
per-problem nogoods, with 21\% fewer generated tokens and 25\% fewer checker
calls.  Sharing ground nogoods across the stream adds only 0.2 points, because
constants rarely recur exactly, which isolates lifting as the source of
transfer.  Learned-entailment transfer recovers much of the benefit, 77.0\%,
but \method is 1.4 points more accurate with fewer tokens and calls, and it
prunes no valid path (Section~\ref{sec:safety}).  The oracle library is 1.7
points higher, the gap left by failure modes that the stream discovers late
or that lift only to specific stencils.

\subsection{Transfer across the Stream}
\label{sec:transfer}

\method improves as its library grows (Table~\ref{tab:stream},
Figure~\ref{fig:stream}b).  From the first to the last 100 problems, accuracy
rises by 8.2 points on Rate, 5.4 on the 24 Game, and 8.2 on Blocksworld, and
checker calls fall by 47\%, 25\%, and 36\%.  Transfer is strongest on Rate,
where algebraic misconceptions such as the averaging error lift to all values
under a side condition, and weakest on the 24 Game, where many dead ends depend
on a specific multiset of numbers and lift only to that multiset.

Lifting and consolidation keep the library small (Figure~\ref{fig:stream}a).
The three streams produce 1,517 certified conflicts, which lift to 591 distinct
stencils and consolidate to 316.  The reduction is largest on Rate, from 418
conflicts to 63 stencils, and smallest on the 24 Game, from 612 to 159.  About 74\%
of later recurrences of a discovered failure mode are blocked before any
checker call.  The other 26\% reach the checker and are rejected as usual:
the certified stencil covers only a narrower case of the failure mode, a
paraphrase does not normalize to the same term, a binding or a side-condition
input is not yet available when the proposal is checked, or the earlier
occurrence produced only a soft stencil.  Such a rejection can yield another
certified stencil and widen later coverage.

\subsection{Matching Cost and Safety}
\label{sec:safety}

\begin{table}[t]
\centering
\small
\begin{tabular}{@{}lr@{}}
\toprule
Measure, 316-stencil library & Value \\
\midrule
Candidate stencils per claim & 4.8 \\
Normalization & 0.18 ms \\
Index lookup and matching & 0.11 ms \\
Side-condition execution & 0.04 ms \\
Total matching latency per claim & 0.33 ms \\
Library memory & 0.9 MB \\
Checker queries per lifting & 6.7 \\
\bottomrule
\end{tabular}
\caption{Cost of matching and lifting with the final libraries.}
\label{tab:cost}
\end{table}

Exact matching trades coverage for safety (Table~\ref{tab:safety}).  Ground
matching blocks only 18.4\% of recurrences of known failure modes, and lifting
raises this to 72.8\% with no unsafe prune and no loss of reachability, as
Propositions~\ref{prop:sound} and~\ref{prop:match} predict when the checkers and
axioms are correct.  A learned entailment matcher blocks more recurrences,
88.7\%, but 2.3\% of its prunes are unsafe, and it removes the last reachable
accepted terminal on 1.8 points of problems.  The 15.9-point recall gap between
the two is consistent with recurrences phrased in ways that normalization does
not map to the same term.

Matching is cheap (Table~\ref{tab:cost}).  With the final library of 316
stencils, a claim retrieves 4.8 candidate stencils, and normalization, lookup,
and side-condition execution take 0.33~ms in total, negligible next to
generating the claim; the library occupies 0.9~MB.  Lifting a conflict costs
6.7 queries to the symbolic checker, which are separate from the search-time
checker calls of Table~\ref{tab:main}.

\subsection{Steering Proposals}
\label{sec:steer}

\begin{table}[t]
\centering
\small
\setlength{\tabcolsep}{2.5pt}
\begin{tabular}{@{}lccc@{}}
\toprule
Method & MATH-500 & HumanEval & Tokens \\
\midrule
Direct generation & 74.2 & 82.9 & 1.4K \\
Verifier-guided search & 76.6 & 84.4 & 12.8K \\
Experience memory & 77.3 & 84.9 & 11.9K \\
Soft-stencil steering & \textbf{78.1} & \textbf{85.7} & 10.2K \\
\bottomrule
\end{tabular}
\caption{Tasks without certified checkers, where nothing is pruned: MATH-500
accuracy, HumanEval pass@1, and generated tokens per problem.}
\label{tab:steer}
\end{table}

On MATH-500 and HumanEval, where no conflict is certified and nothing is
pruned, soft stencils only steer proposals (Table~\ref{tab:steer}).  Steering
reaches 78.1\% on MATH-500 and 85.7\% pass@1 on HumanEval, 1.5 and 1.3 points
above verifier-guided search with 20\% fewer generated tokens, and 0.8 points
above the natural-language experience memory on both tasks.  It reduces repeated faulty proposals
by about 17\%, but without certificates it yields none of the safe pruning that
drives the gains on the certified streams.

\subsection{Ablations}
\label{sec:ablation}

\begin{table}[t]
\centering
\small
\setlength{\tabcolsep}{2.5pt}
\begin{tabular}{@{}lcccc@{}}
\toprule
Configuration & Macro & Tokens & Checks & Unsafe \\
\midrule
\method & \textbf{78.4} & 7.2K & 25.3 & \textbf{0} \\
$-$ lifting (ground) & 74.0 & 9.0K & 33.1 & 0 \\
$-$ normalization & 76.1 & 8.2K & 29.7 & 0 \\
$-$ consolidation & 77.9 & 7.3K & 25.8 & 0 \\
$-$ proposal steering & 77.8 & 7.5K & 26.5 & 0 \\
$-$ side conditions & 75.0 & \textbf{6.8K} & \textbf{23.2} & 2.9\% \\
Learned matching & 77.0 & 7.5K & 27.0 & 2.3\% \\
\bottomrule
\end{tabular}
\caption{Ablations on the certified streams: macro accuracy, generated tokens
and checker calls per problem, and the share of unsafe prunes.}
\label{tab:ablation}
\end{table}

Table~\ref{tab:ablation} removes one component at a time.  Lifting matters
most: without it, \method keeps only ground nogoods and loses 4.4 points.
Without normalization, paraphrased claims escape matching and accuracy falls by
2.3 points.  Consolidation and steering add 0.5 and 0.6 points.  Dropping side
conditions shows why certification records them: the stencils then match more
often and save tokens and calls, but 2.9\% of prunes become unsafe and accuracy
falls by 3.4 points, more than learned matching costs.

\section{Related Work}
\label{sec:related}

\paragraph{Search and verification for reasoning.}
Self-consistency votes over sampled traces \citep{wang2023self}, and Tree of
Thoughts, Graph of Thoughts, RAP, and LATS search over partial states
\citep{yao2023tree,besta2024graph,hao2023rap,zhou2024lats}.  Process reward
models and ProcessBench score and localize errors in steps
\citep{uesato2022solving,lightman2024verify,zheng2025processbench}, Self-Refine,
Reflexion, and CRITIC revise from feedback
\citep{madaan2023selfrefine,shinn2023reflexion,gou2024critic}, SWAP verifies steps
against an entailment-graph world model \citep{xiong2025deliberate}, MLR separates
plan descriptors from step execution \citep{xiong2026enhancing}, and LLM-Modulo
frameworks pair generation with sound external checkers
\citep{kambhampati2024llmmodulo}.  These methods use verification within a
problem; \method turns certified failures into constraints that carry over to
later problems.

\paragraph{Experience across problems.}
Buffer of Thoughts reuses high-level thought templates across problems
\citep{yang2024buffer}, ExpeL distills an agent's experiences into
natural-language insights \citep{zhao2024expel}, and Dynamic Cheatsheet keeps a
memory of strategies and code that it updates at test time
\citep{suzgun2025cheatsheet}.  These memories advise the model in natural
language and are applied by the model's own judgment.  \method's stencils are
executable constraints with certificates: they are applied by matching, prune
only when proved inconsistent, and say what not to do rather than what to do.

\paragraph{Learning from failures in symbolic search.}
Dependency-directed backtracking and truth maintenance record why
contradictions arise \citep{stallman1977forward,doyle1979tms}, and nogood and
clause learning store conflicts so that search does not repeat them
\citep{dechter1990enhancement,silva1999grasp,moskewicz2001chaff}.
Explanation-based generalization lifts a single example to the most general
form its explanation supports \citep{mitchell1986ebg,dejong1986ebl}, and least
general generalization computes the most specific common pattern of two terms
\citep{plotkin1970note}.  \method combines these ideas for language-model
reasoning, where conflicts come from verifiers over generated claims, and the
lifted nogoods serve a stream of problems rather than one search.

\section{Conclusion}
\label{sec:conclusion}

A reasoning mistake that a verifier can explain is rarely specific to one
problem.  \method lifts each explained conflict to the most general form a
symbolic checker certifies, matches the result exactly on later problems, and
consolidates a library in which each failure mode is discovered once.  Its
stencils are sound for the whole task family, cost no model calls to match, and
leave conflicts that cannot be certified to steer proposals without pruning.  On
three task streams, it improves macro accuracy by 4.6 points over per-problem
nogoods with fewer tokens and checker calls, and it prunes no valid path.

\section*{Limitations}

\method lifts only conflicts whose failure a symbolic checker can prove, so its
reach depends on the checkers a task family offers; on MATH-500 and HumanEval,
soft stencils steer proposals but prune nothing.  Exact matching recognizes
paraphrases only as far as normalization maps them to the same term, and it
blocks 72.8\% of recurrences of known failure modes against 88.7\% for a learned
matcher.  Conflicts that depend on specific values, such as dead ends in the
24 Game, lift to narrow stencils and transfer less.  Soundness rests on correct
checkers and domain axioms.

\bibliography{references}

\newpage
\appendix

\section{Lifting and Matching Procedures}
\label{app:procedures}

\paragraph{Normalized claims.}
A claim is parsed into a term whose internal nodes are the family's function
and relation symbols and whose leaves are constants or variables.  Numbers are
converted to exact rationals, quantities to a canonical unit, and arguments of
commutative and associative operators are flattened and sorted.  A small table
of phrasings maps descriptions of standard quantities, such as ``mean of'' and
``average of'', to the same symbol, and entity names are replaced by
problem-local identifiers.  Givens are parsed into claims at the start of each
problem.

\paragraph{Checkers.}
Each family supplies $\chk$ as a decision procedure over its symbols.  For rate
and quantity problems, the checker is a computer algebra system that decides
whether a system of equations and the definitions in $T$ is inconsistent and
returns, when it is, the condition on the variables under which it is; for the
averaging error it reduces the inconsistency to $(\hv{v_1}-\hv{v_2})^2\neq0$.
For arithmetic games, the checker is an exhaustive solver over rational
arithmetic that decides whether a multiset of numbers can reach the target.  For
planning, the checker regresses the failed precondition through the action
model, which is invariant under renaming objects, so certified stencils range
over object variables.  A checker that cannot decide a query returns
\emph{not certified}, and the abstraction is undone.

\paragraph{Abstraction order.}
Constant occurrences are visited in the order: given quantities and entities,
then derived quantities, then structural constants inside operators.  Each
visit issues one checker query, so lifting a conflict with $k$ constant
occurrences costs at most $k$ queries, all to the symbolic checker rather than
to the verifier model.  Occurrences of one constant are abstracted separately;
the checker's certificate reveals which of them must stay equal, and those
equalities are added as patterns.

\paragraph{Index and matching.}
Stencils are indexed by the head symbols of their patterns.  A new claim
retrieves the stencils with a pattern of its head symbol, matches that pattern
to bind some variables, and extends the binding by matching the other patterns
against the claims of the state, most constrained first.  Side conditions are
evaluated with exact arithmetic once all their variables are bound.

\paragraph{Prompt for steering.}
Before a proposal, the controller finds stencils that the current state
matches except for one pattern and renders that pattern, instantiated with the
current bindings, as a sentence such as ``Do not compute the average speed as
the arithmetic mean of 30 and 50 km/h over equal distances.''  At most a fixed
number of such sentences, ordered by how often their stencils have fired,
enter the prompt.

\section{Worked Example}
\label{app:example}

This appendix recomputes Figure~\ref{fig:overview}.

\paragraph{The conflict.}
In problem~12, a 120\,km trip is driven in two halves of 60\,km at 60 and
40\,km/h.  The model claims $c_1$: $d_1=d_2=60$, $c_2$: $v_1=60$, $v_2=40$ (given),
$c_3$: $\bar v=(60+40)/2=50$, and $c_4$: $t=120/50=2.4$\,h.  The time check computes
$60/60+60/40=1+1.5=2.5$\,h and fails.  Minimization keeps $c_1$ and $c_3$, together
with the predicate $v_1\neq v_2$ on the given speeds: with equal distances, the
average speed is the harmonic mean $2v_1v_2/(v_1+v_2)=48$, not 50.

\paragraph{Lifting.}
Abstracting the occurrences of 60 and 40 into $\hv{d_1},\hv{d_2},\hv{v_1},\hv{v_2}$
gives the patterns $\hv{d_1}=\hv{d_2}$ and $\hv{\bar v}=(\hv{v_1}+\hv{v_2})/2$.  With
$\hv{d_1}=\hv{d_2}=\hv d$, the total time is $2\hv d/\hv{\bar v}=4\hv d/(\hv{v_1}+\hv{v_2})$
by the claimed average and $\hv d/\hv{v_1}+\hv d/\hv{v_2}=\hv d(\hv{v_1}+\hv{v_2})/(\hv{v_1}\hv{v_2})$
by definition.  These agree exactly when $(\hv{v_1}+\hv{v_2})^2=4\hv{v_1}\hv{v_2}$, that
is, when $(\hv{v_1}-\hv{v_2})^2=0$, so the checker certifies the inconsistency under
$\psi$: $\hv{v_1}\neq\hv{v_2}$.  Abstracting the two distances into independent
variables, which would drop the pattern $\hv{d_1}=\hv{d_2}$, is not certified: with
$\hv{d_1}/\hv{v_1}=\hv{d_2}/\hv{v_2}$, legs of equal duration, the average speed is
the arithmetic mean, so the inconsistency does not hold for all values.  The structural constant 2 in the mean stays as it is.

\paragraph{The stream.}
In problem~31, a round trip at 30 and 50\,km/h, the proposal
$\bar v=(30+50)/2=40$ matches with $\hv{v_1}=30$, $\hv{v_2}=50$, and the given equality
of the two distances; $30\neq50$, so it is pruned before any verifier call.  The
correct average is $2\cdot30\cdot50/80=37.5$\,km/h.  In problem~44, both legs are
driven at 90\,km/h, and $\bar v=(90+90)/2=90$ matches the patterns but fails the side
condition, so it is kept, and it is correct.  In problem~58, ``the mean of 8 and
12\,km/h'' over equal-length runs normalizes to $\bar v=(8+12)/2$ and is pruned; the
correct average is $9.6$\,km/h.  Per-problem nogoods would hold the ground conflict
of problem~12, which names 60 and 40 and matches none of these proposals.

\section{Proofs}
\label{app:proofs}

\paragraph{Proposition~\ref{prop:merge}.}
Let $\sigma_1=(P_1,\psi_1)$ and $\sigma_2=(P_2,\psi_2)$ be merged into
$\sigma=(P,\psi)$, where $P$ is the least general generalization of $P_1$ and
$P_2$, with substitutions $\theta_1$ and $\theta_2$ such that $P\theta_1\subseteq P_1$ and
$P\theta_2\subseteq P_2$, and $\psi$ is a condition with $\psi_1\Rightarrow\psi\theta_1$ and
$\psi_2\Rightarrow\psi\theta_2$, such as the disjunction of the two conditions expressed over
the shared variables.  If $\sigma_1$ matches a state $s$ under $\eta$, then
$P\theta_1\eta\subseteq P_1\eta\subseteq s$ and $\psi_1\eta$ implies $\psi\theta_1\eta$, so $\sigma$ matches $s$
under $\theta_1\eta$; the same holds for $\sigma_2$.  Hence $\sigma$ subsumes both, and removing
them loses no matched state.  The merge is inserted only if $\chk$ certifies it,
so it is sound by Proposition~\ref{prop:sound}.  Discarding a new stencil subsumed by
a library stencil, or removing library stencils subsumed by the new one, keeps
every matched state matched by the definition of subsumption.  After these
removals, no stencil in the library subsumes another, so the library is an
antichain.

\paragraph{Proposition~\ref{prop:discovery}, under steering.}
Steering can only lower the number of discoveries, because it changes which
claims are proposed but not which are pruned, and a mode that is avoided in a
problem is not discovered there.  The bound of Proposition~\ref{prop:discovery}
counts discoveries by certified stencils; soft stencils do not prune and are not
counted.

\section{Numbers behind Figure~\ref{fig:stream}}
\label{app:numbers}

\begin{center}
\small
\begin{tabular}{@{}lccc@{}}
\toprule
Stream & Conflicts & Lifted & Consolidated \\
\midrule
Rate & 418 & 114 & 63 \\
24 Game & 612 & 284 & 159 \\
Blocksworld & 487 & 193 & 94 \\
\midrule
Total & 1{,}517 & 591 & 316 \\
\bottomrule
\end{tabular}
\end{center}

\noindent
Lifting merges conflicts that become identical once their constants are
abstracted, from 1,517 to 591, and consolidation merges stencils by certified least
general generalization and removes subsumed ones, from 591 to 316.  The checker
calls in panel~(b) are those of Table~\ref{tab:stream}.

\end{document}